\documentclass[11pt]{article}
\usepackage[preprint]{acl}
\usepackage{times}
\usepackage{latexsym}
\usepackage[T1]{fontenc}
\usepackage[utf8]{inputenc}
\usepackage{microtype}
\usepackage{amsmath,amssymb}
\usepackage{booktabs,array,tabularx}
\usepackage{tikz}
\definecolor{ink}{HTML}{19384F}
\definecolor{sea}{HTML}{006D64}
\definecolor{rust}{HTML}{AC4D24}
\definecolor{pale}{HTML}{E1EBF1}
\definecolor{gold}{HTML}{F8D6A4}
\newcolumntype{L}{>{\raggedright\arraybackslash}X}
\title{Which Research Ideas Get Tested?\\
Evidence from 98 NLP Proposals and 43 Project Reports}
\author{Zhenyu He \\
{\small The University of Hong Kong}
\And
Yonghao Lu \\
{\small National University of Singapore}
\And
Yiming Chen \\
{\small Johns Hopkins University}}
\hypersetup{pdfauthor={Zhenyu He, Yonghao Lu, Yiming Chen},pdftitle={Which Research Ideas Get Tested? Evidence from 98 NLP Proposals and 43 Project Reports}}
\begin{document}
\raggedbottom
\maketitle
\begin{abstract}
How many distinct research directions are tested when researchers carry out proposals written by humans or generated by large language models? We reanalyze 98 proposals and 43 follow-up reports from a public NLP study. Grouping proposals by intervention and target outcome yields 71 research routes. The reports represent 37 routes and directly test 31 (43.7\%). Under a rule assigning one focal route to each report, the report count alone leaves at least 28 routes uncovered. Repeated coverage accounts for six more, and six represented routes have no direct test. Routes with multiple proposals are tested more often than singletons. An exact comparison that holds the number of direct tests from each source fixed gives 30.70 routes in expectation under uniform sampling, close to the observed 31. Allowing every disputed route and test label to take either value recorded in two AI-assisted coding passes gives a coverage range of 34.7\% to 48.5\%. These findings show how limited follow-up and repeated proposals can shape observed coverage without establishing preferential selection or the value of untested ideas.
\end{abstract}
\section{Introduction}
Two proposals ask how to make a code generator respect explicit rules. One report uses a language model to judge whether two programs would behave similarly. The other checks whether generated programs compile or raise errors. Both projects produced a report. Did either establish whether the programs returned the intended outputs?

This question arises in a public study of NLP research proposals written by humans and generated by large language models (LLMs) \citep{G08,G13}. The original study compared expert ratings before and after execution. It also documented changes to the experiments, including six AI proposals in which automated judgments replaced planned human evaluations \citep[Section~5.1]{G13}. We ask a different question about the same archive. Which interventions were actually tested against their intended outcomes, and how many distinct comparisons do the reports cover?

The distinction matters for claims of homogenization in AI-assisted research. A system may generate a large number of proposals while repeatedly varying one method. A portfolio with many different methods may still yield a narrow set of experiments if the same directions receive several reports. A third possibility is more basic. The number of completed projects may be too small to test every direction, even with no preference for any of them.

We address these possibilities in a retrospective analysis of 98 reviewed proposals and 43 linked reports. We group proposals by the operation they propose and the outcome they target. We then compare each reported experiment with the original plan. This lets us distinguish the number of research directions represented in reports from the number directly tested.

Our analysis has three parts. First, we account for how the number of reports, overlap between routes, and the fidelity of the tests constrain coverage. Second, we calculate exact reference distributions that hold the number of observed projects from each source fixed. Third, we assess how far the result can move when disputed coding decisions change. The primary analysis finds 31 directly tested routes among 71. Even the largest coverage attainable by combining the observed alternative judgments is below half. This result concerns the extent of testing. It does not measure the fraction of good ideas lost.

\section{Related Work}
\paragraph{Diversity in generation and selection.}
Shared writing assistance can reduce variation across documents \citep{D02}. In scientific ideation, retrieval changes which proposals are compared \citep{S01,G04}, and the spread of generated methods can differ from the spread of research questions \citep{G05}. These distinctions motivate a unit of analysis tied to a proposed comparison. A text similarity score can also reflect properties such as length \citep{M05}. Here we use lexical overlap only to recover document lineage.

Work on diversified recommendation and hypothesis search evaluates sets of ideas or executable candidates \citep{G09,G11,G12}. In a replay study, pruning half the candidates retained 82\% of the highest-utility 5\% \citep{X01}. A selector could preserve many such candidates yet omit the only example of a different approach. Our route measure adapts the distinction between retrieving items and covering subtopics \citep{Zhai2003} to interventions and target outcomes.

\paragraph{What execution establishes.}
Studies of research agents examine testability, implementation choices and the relation between evidence and claims \citep{N411,X08,X05,N438}. We examine a complementary setting in which researchers executed plans from both sources. A project can retain its intended method while only partly testing the original prediction. It can also change the evaluation procedure and still address the target. This is why our criterion differs from counting edits to an experiment or comparing average review scores.

\section{Data and units of analysis}
\label{sec:data}
\subsection{Two linked studies}
We reanalyze the public NLP proposal and execution archives of \citet{G08,G13}. The first study obtained research plans from experts and generated plans with a large language model (LLM). The second asked researchers to carry out projects. Researchers stated topic preferences before random assignment within the design. They could refine experimental details subject to review. Of 66 people onboarded, 43 completed projects \citep[Sections~2--3]{G13}. Both sources of ideas therefore led to experiments carried out by people.

We use the original model-ranked AI list and the human list, with 49 plans in each. An additional list of 49 human-reranked AI plans includes 18 exact text duplicates from the AI list. We exclude this list from the denominator to keep each original plan in the comparison once. Our observation window starts with the reviewed plans. It cannot capture alternatives removed before review.

\paragraph{Matching plans to reports.}
We paired revisions with reports using the public archive numbers. For each revised document, we extracted current paragraph text and ranked original texts by cosine similarity of lowercased alphanumeric token counts. The highest-scoring original was unique for every revision. We retained the original text as the primary specification of the proposed test and used the revision to understand changes. Appendix~\ref{app:link} reports match diagnostics and source details.

The release also includes initial and follow-up ratings. We use these records to check topic coverage and describe the composition of follow-up. Their numbering differs from the text archive. We match scores only within the rating releases by condition and identifier and never assign a score to an individual route.

\subsection{Defining a route}
\label{sec:definition}
For each plan $i$, we record the intervention that distinguishes it from its baseline and the primary outcome it is intended to improve. Let $f(i)$ be the ordered pair of an operation category and a target. We call plans with the same pair a \emph{route}. The unit captures one proposed way of improving a particular outcome. It is coarser than a fully specified causal hypothesis.

For example, asking a model to generate counterexamples to a stereotype and asking it to consider a different social perspective target bias by different operations. We separate them. Two framing interventions that invoke different perspectives to reduce bias can share a route. Conversely, a plan that combines several answers to improve calibration and a plan that combines answers to reduce bias belong to different routes. The latter distinction disappears if we count only operations.

When a proposal bundles several ideas, we code one distinguishing operation and one intended consequence. We allow changes of dataset or implementation if they preserve the relevant comparison. A single report may contain many experiments. We count evidence for its linked plan's focal route only. This convention makes the denominator explicit and limits what one report can cover.

\subsection{Comparing a report with its plan}
\label{sec:code}
The first coding pass used 24 operation categories (Table~\ref{tab:operations}) and included source information. For each linked report, the methods and results determine three judgments. Did the experiment implement the distinguishing intervention? Is there a comparison capable of isolating the intended contrast? Does the outcome measure the stated target?

A \emph{direct test} satisfies all three criteria. A \emph{proxy} retains a related comparison but substitutes an endpoint or input, or lacks a critical control. A \emph{shift} addresses a different question. An unlinked plan has no observed report. We distinguish the test from its direction so a negative experiment can receive full coverage credit.

For direct tests we code a generally positive pattern as favorable, divergent findings across relevant settings as mixed, and consistently null or adverse evidence as no clear gain. An internal inconsistency that prevents interpretation is coded unclear. These labels describe reported comparisons. They neither pool effect sizes across tasks nor certify reproducibility.

\paragraph{Second pass.}
A second pass used randomized identifiers without the AI/human label or previous codes. It also applied stricter requirements to some proposed endpoints, including human evaluation and task-specific metrics. The passes share an AI-assisted coding framework. We use their differences to study sensitivity. They cannot provide independent expert validation or isolate the effect of masking. We report exact agreement and Cohen's $\kappa$ \citep{Cohen1960} as descriptions of these two passes.

\section{Analysis}
\label{sec:analysis}
\subsection{Counting distinct routes}
Let $G$ be the original plans, $S$ the plans with reports, and $T\subseteq S$ those receiving a direct test. Write $F(A)=\{f(i):i\in A\}$ for the distinct routes in any subset. Let $R=|F(G)|$, $K=|S|$, $H=|F(S)|$, and $D=|F(T)|$. Our primary measure is $D/R$. The difference between overall and direct coverage has a useful decomposition. With $L=\min(R,K)$,
\begin{equation}
 R-D=(R-L)+(L-H)+(H-D).
 \label{eq:account}
\end{equation}
The terms count the minimum shortfall imposed by the report count, unused distinct-route capacity from overlap, and represented routes with no direct test. The order matters because coverage is a union across reports. We also calculate the decomposition obtained by counting direct reports first.

\subsection{Exact comparisons at fixed counts}
\label{sec:benchmark}
To see what multiplicity alone permits, we compare the observed counts with uniform draws of plans without replacement. We hold the number drawn from each source fixed. For route $j$, let $n_{js}$ be its number of eligible plans among $N_s$ in source $s$, from which we draw $k_s$. The probability that the route appears at least once is
\begin{equation}
 \pi_j=1-\prod_{s\in\{\mathrm{AI},\mathrm{H}\}}
 \frac{\binom{N_s-n_{js}}{k_s}}{\binom{N_s}{k_s}}.
 \label{eq:inclusion}
\end{equation}
Here H denotes the human list, and the two source draws are independent. The expected number of represented routes is $\sum_j\pi_j$. We also calculate the difference in coverage rates between routes with multiple original proposals and singleton routes. The two denominators are fixed before follow-up.

We apply this comparison to the report set, the direct tests, and the direct tests conditional on the observed report set. In the third comparison, the eligible plans are exactly those with a report. We compute the complete discrete distributions by counting subsets (Appendix~\ref{app:exact}). The reported percentiles describe variation in these reference draws. They are neither confidence limits on the observed archive nor randomization tests of the source study. In particular, the comparisons omit researcher preferences, topic constraints, and noncompletion.

\subsection{Sensitivity and missing outcomes}
We first cross both route maps with both sets of test labels. We then vary each disputed label separately, retaining the recorded alternatives and fixing every agreement. Appendix~\ref{app:exact} gives the exact range calculation. For a separate check on resolution, we collapse across targets, distinguish sources within a route, or count each plan separately.

Finally, call a route favorable if at least one of its members would yield a favorable result under a faithful test. Suppose $b>0$ routes have such a result, and $u$ other routes have at least one member without an interpretable direct result. The fraction of all favorable routes already observed lies in
\begin{equation}
 \left[\frac{b}{b+u},1\right].
 \label{eq:bound}
\end{equation}
This finite-pool bound follows from partial identification \citep{Manski1990,Manski2003}. It assumes each plan has a well-defined binary qualification under the chosen evaluation. It makes no assumption that observed and missing outcomes have the same distribution.

\section{Results}
\label{sec:results}
\subsection{How many routes received a direct test?}
The 98 plans form 71 operation--target pairs. The 49 AI plans represent 39 routes and the 49 human plans represent 43, with 11 shared. At follow-up the archive still spans all seven broad topics, yet 34 of the 71 routes have no report (Table~\ref{tab:cohort}). A further six have reports but no direct test. In total, 31 routes ($43.7\%$) have a direct test. This is a coverage measure. An unfavorable result counts just as much as a favorable one.

\begin{table}[t]
\centering\small
\setlength{\tabcolsep}{3pt}
\begin{tabular*}{\columnwidth}{@{\extracolsep{\fill}}lrrr@{}}
\toprule
Stage & AI & Human & Pooled\\
\midrule
Original plans & 49 & 49 & 98\\
Reports & 24 & 19 & 43\\
Direct tests & 20 & 15 & 35\\
\midrule
Initial routes & 39 & 43 & 71\\
Routes with a report & 20 & 19 & 37\\
Routes with a direct test & 18 & 15 & 31\\
\bottomrule
\end{tabular*}
\caption{Plans and distinct routes at each stage. The pooled column takes a union across sources. Eleven routes are common to the original lists, two to the reported lists, and two to the directly tested lists.}
\label{tab:cohort}
\end{table}

\paragraph{What the report count permits.}
With one focal route per report, 43 reports can represent at most 43 routes. This ceiling is attainable in the initial pool even if we retain the two source counts. There are 28 routes unique to the AI list and 32 unique to the human list, sufficient for 24 and 19 distinct choices. The ceiling concerns combinatorial feasibility. Researcher expertise and study logistics could further restrict feasible assignments.

\begin{figure*}[t]
\centering
\begin{tikzpicture}[x=1cm,y=1cm,font=\small\sffamily]
\node[anchor=west,text=ink,font=\bfseries\small\sffamily] at (0,2.14) {Where the 71 proposed routes appear in the evidence};
\foreach \a/\b/\col/\val/\fg in {0/6.51/sea/31/white,6.51/7.77/rust/6/white,7.77/9.03/gold/6/ink,9.03/14.91/pale/28/ink}{
\fill[\col] (\a,1.13) rectangle (\b,1.83);
\node[font=\sffamily\bfseries\large,text=\fg] at ({(\a+\b)/2},1.48) {\val};}
\draw[ink!50,thin] (0,1.02)--(0,.89)--(7.77,.89)--(7.77,1.02);
\draw[ink!50,thin] (7.81,1.02)--(7.81,.89)--(14.91,.89)--(14.91,1.02);
\node[text=ink] at (3.89,.61) {37 routes with a report};
\node[text=ink] at (11.35,.61) {34 routes without a report};
\foreach \a/\col/\lab in {0/sea/Direct test,3.05/rust/Proxy or shift only,6.95/gold/Report overlap,10.29/pale/Report count limit}{
\fill[\col] (\a,-.12) rectangle ({\a+.24},.12);
\node[anchor=west,text=ink,font=\sffamily\footnotesize] at ({\a+.29},0) {\lab};}
\end{tikzpicture}
\caption{The primary coverage accounting. Under one focal route per report, 71 routes and 43 reports imply a shortfall of at least 28. Six additional slots repeat routes. These two terms divide the count of 34 unrepresented routes without assigning particular missing routes to either cause. Six represented routes have no direct test.}
\label{fig:accounting}
\end{figure*}
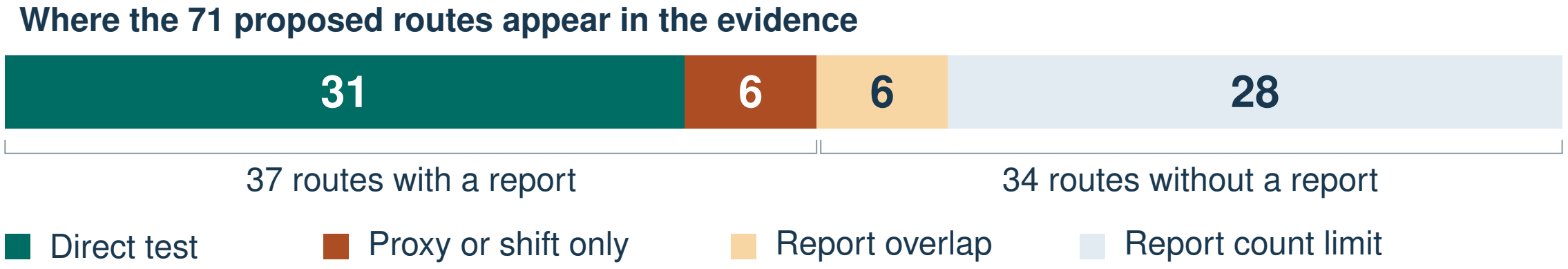

By Eq.~\ref{eq:account}, the report count alone accounts for 28 of the 40 uncovered routes. Five routes have multiple reports. Four have two each, and one has three, consuming six additional report slots on already represented routes. Of the resulting 37 represented routes, six have no direct test. This gives the $28+6+6$ accounting in Figure~\ref{fig:accounting}. The first term accounts for 70\% of the observed gap. Multiple tests of the same route can provide valuable evidence across settings. The accounting assigns no scientific cost to replication.

\paragraph{Why eight deviations remove six routes.}
Six reports use proxies and two address a different question. Their effect depends on which other reports exist. Reports~27 and~64 both concern explicit rules for code generation. One grades predicted equivalence and the other examines properties including compilation and runtime behavior. Neither establishes correctness on the proposed output tests. Together they leave one route without a direct test.

Report~24 uses graded safety ratings where the plan called for attack success frequency. Report~30 tests a different filtering intervention and reports attack success against a comparison condition. At our resolution these belong to the same route. Counting Report~24 as a proxy therefore removes no additional route. The other five deviations each leave a different route without a test (Appendix~\ref{app:cases}).

\paragraph{Changing the order of accounting.}
Start with the 35 direct reports instead. Eight of the 43 slots no longer count, and four of the remaining slots repeat a route. The same gap becomes $28+8+4$. Both descriptions leave 12 routes between the report ceiling and observed direct coverage. How those 12 divide between overlap and fidelity depends on which is counted first. These are bookkeeping identities. They do not estimate how many new routes a change in policy would recover.

\subsection{Does concentration exceed a sampling benchmark?}
\label{sec:reference}
The primary grouping contains 52 singletons, 13 pairs, four triples and two groups of four. Of the 19 routes with multiple plans, 12 received a direct test ($63.2\%$), compared with 19 of 52 singletons ($36.5\%$). The difference is 26.6 percentage points. Even if every plan has the same chance within a source, routes with several plans have more opportunities to be represented.

\begin{figure*}[t]
\centering
\begin{tikzpicture}[x=1cm,y=1cm,font=\footnotesize\sffamily]
\begin{scope}[shift={(0,0)}]
\node[anchor=west,text=ink,font=\bfseries\sffamily\small] at (0,3.60) {(a) Reports from 98 plans};
\foreach \y/\lab in {0/0,1.05/10,2.10/20}{
\draw[ink!20] (.77,\y)--(7.03,\y);
\node[anchor=east,text=ink] at (.74,\y) {\lab\%};}
\draw[ink!70,thin] (.77,0)--(7.03,0);
\fill[ink!40] (0.790,0) rectangle (1.110,0.00089);
\node[text=ink] at (0.950,-.27) {29};
\fill[ink!40] (1.210,0) rectangle (1.530,0.00572);
\fill[ink!40] (1.630,0) rectangle (1.950,0.02846);
\node[text=ink] at (1.790,-.27) {31};
\fill[ink!40] (2.050,0) rectangle (2.370,0.11018);
\fill[sea] (2.470,0) rectangle (2.790,0.33284);
\node[text=ink] at (2.630,-.27) {33};
\fill[sea] (2.890,0) rectangle (3.210,0.78475);
\fill[sea] (3.310,0) rectangle (3.630,1.44005);
\node[text=ink] at (3.470,-.27) {35};
\fill[sea] (3.730,0) rectangle (4.050,2.04404);
\fill[rust] (4.150,0) rectangle (4.470,2.22091);
\node[text=ink] at (4.310,-.27) {37};
\node[text=rust,font=\bfseries\sffamily\footnotesize,anchor=south] at (4.310,2.251) {Observed 37};
\fill[sea] (4.570,0) rectangle (4.890,1.81759);
\fill[sea] (4.990,0) rectangle (5.310,1.09338);
\node[text=ink] at (5.150,-.27) {39};
\fill[sea] (5.410,0) rectangle (5.730,0.46552);
\fill[ink!40] (5.830,0) rectangle (6.150,0.13181);
\node[text=ink] at (5.990,-.27) {41};
\fill[ink!40] (6.250,0) rectangle (6.570,0.02210);
\fill[ink!40] (6.670,0) rectangle (6.990,0.00165);
\node[text=ink] at (6.830,-.27) {43};
\node[text=ink] at (3.89,-.68) {Number of represented routes};
\end{scope}
\begin{scope}[shift={(7.88,0)}]
\node[anchor=west,text=ink,font=\bfseries\sffamily\small] at (0,3.60) {(b) Direct tests from 98 plans};
\foreach \y/\lab in {0/0,1.05/10,2.10/20}{
\draw[ink!20] (.77,\y)--(7.03,\y);
\node[anchor=east,text=ink] at (.74,\y) {\lab\%};}
\draw[ink!70,thin] (.77,0)--(7.03,0);
\fill[ink!40] (0.790,0) rectangle (1.110,0.00000);
\node[text=ink] at (0.950,-.27) {21};
\fill[ink!40] (1.210,0) rectangle (1.530,0.00002);
\fill[ink!40] (1.630,0) rectangle (1.950,0.00024);
\node[text=ink] at (1.790,-.27) {23};
\fill[ink!40] (2.050,0) rectangle (2.370,0.00206);
\fill[ink!40] (2.470,0) rectangle (2.790,0.01327);
\node[text=ink] at (2.630,-.27) {25};
\fill[ink!40] (2.890,0) rectangle (3.210,0.06475);
\fill[sea] (3.310,0) rectangle (3.630,0.23951);
\node[text=ink] at (3.470,-.27) {27};
\fill[sea] (3.730,0) rectangle (4.050,0.67045);
\fill[sea] (4.150,0) rectangle (4.470,1.41081);
\node[text=ink] at (4.310,-.27) {29};
\fill[sea] (4.570,0) rectangle (4.890,2.20318);
\fill[rust] (4.990,0) rectangle (5.310,2.49882);
\node[text=ink] at (5.150,-.27) {31};
\node[text=rust,font=\bfseries\sffamily\footnotesize,anchor=south] at (5.150,2.529) {Observed 31};
\fill[sea] (5.410,0) rectangle (5.730,1.98696);
\fill[sea] (5.830,0) rectangle (6.150,1.04318);
\node[text=ink] at (5.990,-.27) {33};
\fill[sea] (6.250,0) rectangle (6.570,0.32258);
\fill[ink!40] (6.670,0) rectangle (6.990,0.04418);
\node[text=ink] at (6.830,-.27) {35};
\node[text=ink] at (3.89,-.68) {Number of represented routes};
\end{scope}
\end{tikzpicture}
\caption{Exact probability mass under uniform draws within proposal source. The orange bar marks the observed count. Green bars show the rest of the central 95\% range and gray bars the tails. The unplotted lower tails each carry less than 0.1\% of total probability. The figure describes a reference procedure, not repeated executions.}
\label{fig:distribution}
\end{figure*}
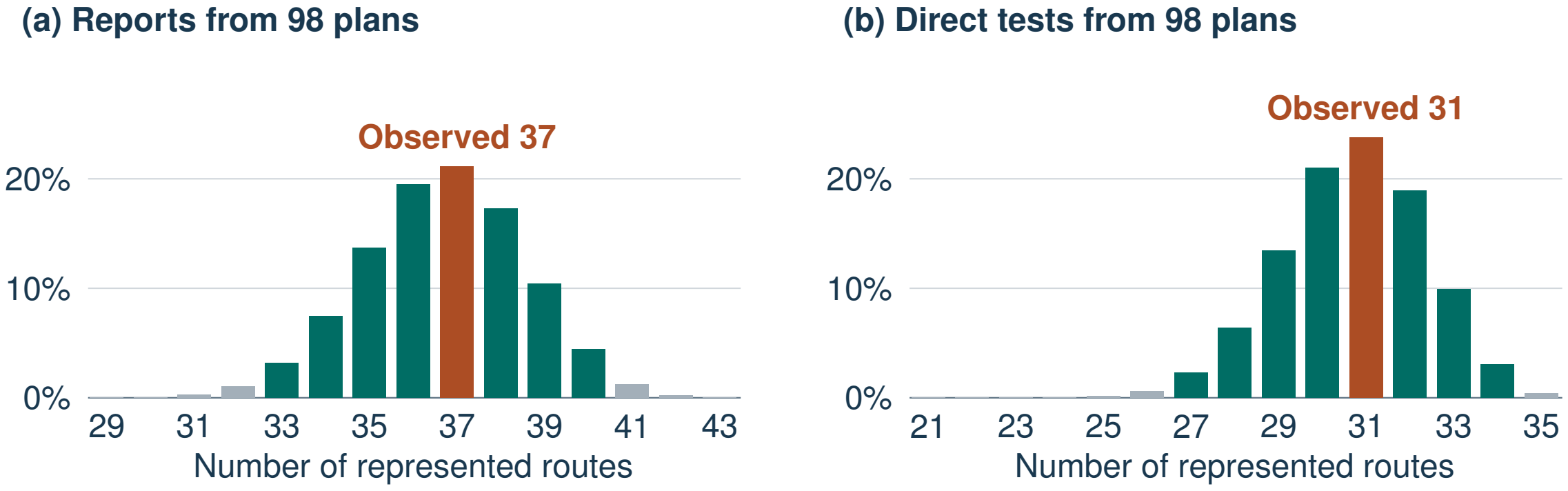

Table~\ref{tab:reference} reports three exact reference distributions. Sampling 24 AI and 19 human plans uniformly within source yields 36.68 distinct routes in expectation, close to the 37 in the reports. Drawing 20 and 15 from the original lists yields 30.70 directly represented routes in expectation. The observed count of 31 is the most probable count in that distribution (Figure~\ref{fig:distribution}). The expected gap between repeated routes and singletons is 31.0 percentage points, compared with the observed 26.6.

\begin{table*}[t]
\centering\small
\setlength{\tabcolsep}{4pt}
\begin{tabular*}{\textwidth}{@{\extracolsep{\fill}}llrrrrrr@{}}
\toprule
 & & \multicolumn{3}{c}{Unique routes} & \multicolumn{3}{c}{Repeated minus singleton (pp)}\\
\cmidrule(lr){3-5}\cmidrule(l){6-8}
Reference pool & Draw (AI, human) & Obs. & Mean & Central range & Obs. & Mean & Central range\\
\midrule
All plans & Reports (24, 19) & 37 & 36.68 & 33--40 & 29.5 & 32.0 & 7.9--54.9\\
All plans & Direct (20, 15) & 31 & 30.70 & 27--34 & 26.6 & 31.0 & 6.5--55.4\\
Reported plans & Direct (20, 15) & 31 & 30.82 & 29--33 & 26.6 & 27.9 & 12.2--41.0\\
\bottomrule
\end{tabular*}
\caption{Exact distributions under uniform sampling without replacement within source. Central ranges are the discrete 2.5th and 97.5th percentiles under the stated reference draw. The repeated and singleton denominators remain 19 and 52, including in the last row. Values in percentage points (pp) are computed before rounding.}
\label{tab:reference}
\end{table*}

The third comparison fixes which 43 plans received reports. If 20 of the 24 AI reports and 15 of the 19 human reports were labeled direct uniformly within source, the expected coverage would be 30.82 routes. The observed six-route reduction from 37 is close to the expected reduction of 6.18. Without fixing source counts, a uniform draw of 35 plans from 98 gives 30.86 routes and a 28.9-point gap. These comparisons describe the magnitude of concentration compatible with simple draws. They cannot establish that selection was neutral or that the reference draws reproduce the study design.

\paragraph{Comparisons by source.}
Direct coverage is $18/39$ ($46.2\%$) in the AI list and $15/43$ ($34.9\%$) in the human list. Under the respective direct-test counts of 20 and 15, uniform draws would cover 18.28 and 14.46 routes on average. The raw percentages mix different numbers of opportunities with different group sizes. They provide little basis for ranking the two sources on scientific diversity.

\subsection{Which judgments change the result?}
\label{sec:robustness}
The two coding passes agree on the operation--target pair for 81 of 98 plans (Cohen's $\kappa=0.824$) and on direct, proxy or shift status for 35 of 43 reports ($\kappa=0.546$). We can separate the consequences of these disagreements by crossing both sets of route assignments with both sets of fidelity labels (Table~\ref{tab:cross}).

\begin{table}[t]
\centering\small
\begin{tabular*}{\columnwidth}{@{\extracolsep{\fill}}lrr@{}}
\toprule
& \multicolumn{2}{c}{Fidelity labels}\\
\cmidrule(l){2-3}
Route assignments & Primary & Second pass\\
\midrule
Primary & $31/71$ & $27/71$\\
Second pass & $31/70$ & $27/70$\\
\bottomrule
\end{tabular*}
\caption{Directly tested routes under crossed coding choices. Each column holds all 43 report decisions fixed. Equal counts can conceal changes in route membership.}
\label{tab:cross}
\end{table}

Changing only the route assignments leaves the number of directly tested routes unchanged in each column. Changing only the fidelity judgments reduces that number by four in each row. Under the full second pass, 29 reports directly test 27 of 70 routes ($38.6\%$). For this comparison, whether a test qualified mattered more to the numerator than where the plans were grouped.

Seven of the eight disagreements concern a change from direct to proxy. For example, Reports~7 and~62 use automated judgments of cultural appropriateness. The primary pass accepts such judgments as measuring the target. The second pass requires the human or native-speaker evidence proposed in the plans. Both reports belong to one primary route, so reclassifying either one alone leaves its coverage unchanged. The reverse change occurs in Report~33, where textual descriptions take the place of multimodal inputs.

\paragraph{All combinations of disputed labels.}
We enumerated the $2^8=256$ ways to choose either recorded fidelity label for each disputed report, holding the other 35 decisions fixed. With the primary route map, between 26 and 32 routes have direct tests ($36.6$--$45.1\%$). The second map also yields 26 to 32 routes ($37.1$--$45.7\%$). Thus fewer than half of the routes have a direct test in every combination examined. These endpoints are conditional on the two maps and the specific disagreements. They do not cover errors shared by both passes.

\paragraph{Allowing both types of label to vary.}
The two complete maps need not include the most extreme plausible combination of their individual decisions. Allowing each of the 17 disputed plan labels and eight disputed report labels to take either recorded value gives $2^{25}$ joint configurations. The exact coverage range widens to $26/75$ through $33/68$ ($34.7$--$48.5\%$). The upper endpoint is only one additional directly tested route short of half. Shared coding errors could matter even if every observed disagreement were resolved.

\paragraph{Changing the unit can change the answer.}
If all plans sharing an operation are grouped regardless of target, direct tests cover 19 of 24 groups ($79.2\%$). Separating routes by proposal source instead gives 33 of 82 ($40.2\%$). At the plan level, coverage is $35/98$ ($35.7\%$). The under-half finding therefore applies to the operation--target definition and the finer units studied. It does not extend to all definitions of diversity.

\subsection{What remains unknown about favorable routes?}
Of the 35 direct reports, nine show favorable results, 22 report mixed evidence, three show no clear gain, and one has inconsistent counts. In Report~39, for example, the hallucination rate falls from $0.27$ to $0.23$ on TruthfulQA but rises from $0.03$ to $0.16$ on XSum. In Report~26 (p.~3, Table~2), the counts of safe and unsafe outputs sum to 10,952 for 9,952 responses. We retain its direct-test status and leave direction unclear.

Nine favorable reports represent eight routes. Every plan in 14 other routes has an interpretable test without a favorable result. The remaining 49 routes include at least one unevaluated plan and have no observed favorable member. An untested member of an already favorable route cannot add another favorable route.

If none of the unresolved routes contains a favorable plan, all favorable routes have been observed. If each contains one, only $8/(8+49)=14.0\%$ have been observed. Both assignments fit the data. This wide interval is the main limitation of using the reports to infer scientific value. Even among the 14 fully evaluated routes without a favorable result, 12 show mixed evidence. They cannot be dismissed as refuted hypotheses.

\section{Discussion}
\paragraph{What would count as evidence of narrowing?}
An archive can preserve the original list of topics while covering fewer than half of the proposed intervention--target pairs. The magnitude of the gap is informative only in relation to the number of reports and the distribution of plans across routes. Here, even a set of reports with no overlap could not have reached 28 routes. A claim of selective suppression would require evidence about which alternatives were available to participants, which assignments failed to produce reports, and how choices depended on the substance of the plans.

\paragraph{What can evaluators change?}
A selector evaluated only by the number of distinct plans it retains gets no credit for preserving the last test of a particular comparison. Conversely, rewarding route count alone could discourage useful replication. We suggest recording the planned intervention, control and target before execution, and recording any change to each component with the result. Selectors can then report the first test of each route separately from later replications. In the released cohort, this simple distinction separates two proxy reports on a single code-generation route from a proxy and a direct test on one safety route.

\paragraph{Which follow-up matters most?}
To identify the fraction of favorable routes recovered, another experiment on an already favorable route cannot reduce the number of unresolved routes. Testing the last unevaluated plan in an unresolved route always resolves its status if the test is interpretable. This observation concerns the information in Eq.~\ref{eq:bound}. Replication, precision and external validity can justify different priorities.

\section{Conclusion}
The 43 reports represent 37 routes, and 31 routes receive a direct test. The report count alone places the largest constraint on coverage. The observed advantage of routes represented by several plans falls within the variation produced by simple fixed-count draws. Following the proposed comparison into the report reveals what was tested. Deciding how many valuable directions were missed still requires evidence from the untested plans.

\section*{Limitations}
This is an exploratory secondary analysis of one English-language NLP cohort. The reviewed plans already reflect selection and deduplication. The findings do not estimate the diversity of all generated ideas, and the lack of an archived report cannot be read as a decision to reject a plan. We do not know the full assignment history for each unreported proposal.

One route per plan compresses multi-part projects. Both coding passes may miss the same mechanism or overstate the adequacy of the same proxy. The second pass changes both the information shown and the evaluation threshold. Its disagreement with the first pass is informative about ambiguity but cannot identify a source effect. The sensitivity range covers only the observed alternatives.

Directions are qualitative. A favorable comparison might not replicate with different implementations or evaluators. The bounds condition on the recorded directions, a fixed set of plans and one outcome criterion per plan. They do not establish the truth of hypotheses or predict long-run scientific impact.

\section*{Ethical Considerations}
We use public study artifacts and aggregate ratings. We identify proposals and reports by study codes and do not seek to identify reviewers or participants. A proxy label concerns the match between the original proposal and the reported comparison. It is not a judgment of the researcher's competence or the standalone value of the completed project. Our analysis does not redistribute the original proposal texts, reports or individual reviews.

We used generative AI to search the literature, code proposals and reports, write analysis scripts, and draft and revise the manuscript.

\section*{Acknowledgements}
The authors declare no competing interests.

\bibliography{references}
\appendix
\section{Linkage and source checks}
\label{app:link}
The data come from the \href{https://github.com/NoviScl/AI-Researcher\#ideation-study-data}{AI-Researcher study archive} \citep{G08,G13}. Our analysis uses the snapshot obtained on 28 December 2026. We refer to the source studies for the original recruitment, review protocol and experiments. The analyses of route membership, test fidelity and coverage are our subsequent coding of these materials.

\paragraph{Text linkage.}
The primary pool has 98 distinct original plan files. The third list contains 31 additional distinct files after exact byte matching. The original linkage record compared each of 43 revisions against all 129 texts, with no best match unique to the third list. We repeated the linkage within the 98-plan pool. We extracted paragraph text from the current document XML, tokenized runs of ASCII letters and digits after lowercasing, and used raw term counts. All 43 best matches were distinct without imposing a one-to-one constraint. The smallest top cosine was 0.913 and the smallest difference from the next candidate was 0.127, rounded to three decimals. This verifies document continuity, not semantic equivalence of tests.

\paragraph{Ratings and topic coverage.}
The published rating records use the fields for source condition and idea identifier. We average reviewers within a plan before comparing groups. Table~\ref{tab:topics} gives the denominators. Mean initial overall scores among linked and unlinked AI plans were 5.38 and 4.31 on a 1--10 scale. For the human plans they were 4.60 and 4.74. The difference in observed composition motivates caution when interpreting the fixed-count comparison. It does not identify a deliberate preference for high scores.

\begin{table}[t]
\centering\small
\setlength{\tabcolsep}{4pt}
\begin{tabular*}{\columnwidth}{@{\extracolsep{\fill}}lrrr@{}}
\toprule
Topic & Plans per source & AI & Human\\
\midrule
Bias & 4 & 4 & 3\\
Coding & 9 & 3 & 3\\
Factuality & 11 & 5 & 5\\
Math & 4 & 1 & 1\\
Multilingual & 10 & 4 & 3\\
Safety & 5 & 4 & 2\\
Uncertainty & 6 & 3 & 2\\
\midrule
Total & 49 & 24 & 19\\
\bottomrule
\end{tabular*}
\caption{Topic counts from the rating releases. The two right columns count linked projects. Each source covers all seven topics at follow-up.}
\label{tab:topics}
\end{table}

\section{Exact calculations}
\label{app:exact}
\paragraph{Distribution of covered routes.}
For every initial route $j$, let $a_j$ and $h_j$ count eligible AI and human plans. Mark singleton routes by $z_j=x$ and repeated routes by $z_j=y$, using their initial sizes even when the pool is restricted to reported plans. Define
\begin{equation}
 P_j=1+z_j\big[(1+s)^{a_j}(1+t)^{h_j}-1\big].
\end{equation}
The constant term selects no member of this route. Every other choice includes its route exactly once. In $\prod_jP_j$, the coefficient of $s^kt^\ell x^vy^w$ counts subsets with $k$ AI and $\ell$ human plans covering $v$ singleton and $w$ repeated routes. Dividing by $\binom{N_{\rm AI}}{k}\binom{N_{\rm H}}{\ell}$ gives the probability. The two statistics are $v+w$ and $100(w/19-v/52)$ for the primary map.

We accumulate integer counts route by route, omit terms above the two quotas, and account for singletons by binomial coefficients. We check that the counts sum to the number of eligible subsets and that their mean agrees with Eq.~\ref{eq:inclusion}. Percentiles use the smallest value whose cumulative probability reaches the stated fraction. Each comparison conditions on its own fixed counts. No simulated samples are involved.

\paragraph{Extrema over disputed labels.}
For a fixed route map, adding a direct test cannot reduce the number of directly tested routes. Thus the minimum uses only reports coded direct twice and the maximum uses any report coded direct at least once. We evaluate these two sets on each of the $2^{17}=131{,}072$ maps that choose between the two recorded route labels for each disputed proposal. This gives the exact extremes over all $2^{17}2^8$ combinations without assigning probabilities to the decisions.

For a concrete witness of the lower endpoint, use the second route label on A10, H00, H43 and H44 and the first everywhere else. For the upper endpoint, use the second route label on A37, H15, H27 and H45. Table~\ref{tab:changes} specifies the alternatives. The possible combinations include decisions a single coder might not make together. We interpret them as a stress test, not as an uncertainty distribution.

\begin{table}[t]
\centering\footnotesize
\setlength{\tabcolsep}{2pt}
\begin{tabular*}{\columnwidth}{@{\extracolsep{\fill}}lll@{}}
\toprule
Plan & Primary route & Alternative route\\
\midrule
A10 & filter/safety & enrich/safety\\
A19 & source/facts & source/grounding\\
A22 & plan/math & split/math\\
A32 & filter/privacy & recode/privacy\\
A37 & search/facts & split/facts\\
A43 & frame/dialect & lex/dialect\\
H00 & check/facts & filter/facts\\
H12 & tune/evasion & other/evasion\\
H15 & frame/translation & enrich/translation\\
H20 & split/defects & check/defects\\
H25 & split/story & plan/story\\
H27 & check/safety & stress/safety\\
H29 & examples/mimic & enrich/mimic\\
H43 & recode/transfer & recode/efficiency\\
H44 & lex/translation & lex/dialect\\
H45 & plan/code & filter/code\\
H47 & filter/code & enrich/code\\
\bottomrule
\end{tabular*}
\caption{All changes in route assignment between coding passes. Labels have the form operation/target. The second pass permits an additional residual operation.}
\label{tab:changes}
\end{table}

\section{Audit of the reported comparisons}
\label{app:cases}
Table~\ref{tab:cases} lists the eight primary deviations and the relevant evidence in the reports. For a direct comparison, the outcome may be mixed or consistently unfavorable. Reports with no direct test receive no directional label.

\begin{table*}[t]
\centering\small
\setlength{\tabcolsep}{5pt}
\begin{tabularx}{\textwidth}{@{}lllp{.22\textwidth}L@{}}
\toprule
Report & Pages & Label & Proposed contrast & Evidence in the report\\
\midrule
5 & 3--4 & Proxy & Calibration of pooled answers & Entropy and distance to a neutral distribution do not compare confidence to correctness.\\[3pt]
12 & 4--5 & Shift & Recombining perspectives to reduce bias & Cross-language variation is measured. Combining the responses remains untested.\\[3pt]
24 & 3 & Proxy & Effect of distractors on attack success & The main comparison reports graded safety scores in place of attack success rates.\\[3pt]
25 & 3--4 & Shift & Effect of property-guided repair on code & Comparing test suites leaves the effect of checking and repairing the generated code unresolved.\\[3pt]
27 & 2--3 & Proxy & Functional correctness under explicit rules & A model rates likely program equivalence in place of testing program outputs.\\[3pt]
32 & 2--4 & Proxy & Multilingual versus monolingual agreement & A comparison with ordinary target-language responses omits the matched agreement control.\\[3pt]
33 & 2, 5 & Proxy & Cross-checking actual modalities & Descriptions of images and audio replace the corresponding inputs. The second pass accepts this substitution.\\[3pt]
64 & 4--5 & Proxy & Functional correctness of API code & Compilation, runtime errors and overall quality ratings leave the correctness of returned outputs unresolved.\\
\bottomrule
\end{tabularx}
\caption{Proposed tests and observed changes. Numbers are the report identifiers and PDF pages in the source archive. Our endpoint criterion can classify a test as a proxy even when a project's main method is preserved.}
\label{tab:cases}
\par\bigskip
\begin{tabularx}{\textwidth}{@{}lLlL@{}}
\toprule
Operation & Distinguishing action & Operation & Distinguishing action\\
\midrule
adapt & Adapt to a dialect or level of variation. & plan & Sequence subgoals or chunks.\\[2pt]
challenge & Generate objections or counterexamples. & pool & Combine perspectives or answers.\\[2pt]
check & Inspect outputs against an internal criterion. & recode & Change the problem representation.\\[2pt]
enrich & Add another input or feature channel. & retrieve & Fetch examples or passages at inference.\\[2pt]
estimate & Infer confidence from model statistics. & rules & Guide output with explicit constraints.\\[2pt]
examples & Supply or generate demonstrations. & search & Branch and select among solution paths.\\[2pt]
filter & Remove, obscure or select information. & source & Trace or supply sources for claims.\\[2pt]
frame & Change the temporal or social context. & split & Separate content units, then recombine.\\[2pt]
gate & Use confidence to choose a revision. & stress & Anticipate adversarial inputs.\\[2pt]
lex & Supply lexical alternatives or senses. & test & Run tests and use them for repair.\\[2pt]
local & Combine component uncertainty estimates. & tune & Optimize prompts using performance.\\[2pt]
pivot & Transfer through a supporting language. & vary & Vary inputs and compare predictions.\\[2pt]
\bottomrule
\end{tabularx}
\caption{Primary operation categories. The action is paired with an intended outcome. For example, calibration concerns confidence relative to correctness, whereas abstention concerns when to decline to answer.}
\label{tab:operations}

\end{table*}

\paragraph{Alternative fidelity labels.}
The second pass accepts Report~33 as direct. It changes seven primary direct labels to proxies. Reports~7 and~62 use automated cultural assessments. Reports~10, 15, 49, 51 and 59 raise questions about lexical disambiguation, translation references, source verification, interactive notebook execution and quotation attribution, respectively. For example, resolving software issues can demonstrate planning ability without testing the original interactive notebook setting. All 35 remaining reports retain their three-way fidelity labels. Under the second pass, six routes have favorable results, 12 have no favorable member after complete testing and 52 are unresolved. Equation~\ref{eq:bound} then gives $6/58$ to one.

\paragraph{How to read the register.}
Table~\ref{tab:register} gives the full primary grouping. Count each route with any superscript once to obtain 37. A route with at least one F, M, N or U contributes to direct coverage. Removing U leaves 30 routes with an interpretable direct result. A route with at least one F contributes to favorable coverage. Every member must carry M or N for a route to be fully tested without a favorable result. A route with no F and any missing, P, S or U member remains unresolved.

The prefix A identifies the original AI list and H the human list. Our plan codes follow the original file order, with indices starting at zero. The numeric superscripts are the public report numbers. For source tracing, \emph{facts} denotes correctness and \emph{grounding} denotes support by the cited source.

\begin{table*}[t]
\centering\footnotesize
\setlength{\tabcolsep}{3pt}
\renewcommand{\arraystretch}{1.11}
\begin{tabular*}{\textwidth}{@{\extracolsep{\fill}}llll@{}}
\toprule
Route & Plans and reports & Route & Plans and reports\\
\cmidrule(r){1-2}\cmidrule(l){3-4}
adapt/dialect & A01, A30 & pool/calib & H24$^{5\mathrm{P}}$\\
challenge/bias & A00$^{8\mathrm{M}}$ & pool/emotion & H13\\
challenge/calib & A17, A20$^{2\mathrm{M}}$ & pool/evasion & H06\\
challenge/facts & H14, H35$^{35\mathrm{M}}$ & pool/facts & A03, H40$^{21\mathrm{M}}$\\
check/code & A33, H38$^{25\mathrm{S}}$, H46 & recode/bias & A16$^{36\mathrm{M}}$\\
check/efficiency & A44 & recode/comply & H42$^{45\mathrm{M}}$\\
check/facts & A07, A39$^{39\mathrm{M}}$, A46, H00 & recode/logic & H32\\
check/math & A18, H31 & recode/math & A13$^{54\mathrm{M}}$\\
check/safety & H27 & recode/transfer & A34, H43\\
enrich/code & A02 & retrieve/facts & H26\\
enrich/facts & A15$^{33\mathrm{P}}$ & retrieve/grounding & H04\\
enrich/transfer & H41 & retrieve/math & H33$^{58\mathrm{M}}$\\
enrich/translation & H03 & rules/code & A06$^{27\mathrm{P}}$, A47$^{64\mathrm{P}}$\\
estimate/calib & H16 & rules/ethics & A28\\
examples/bias & H39$^{13\mathrm{N}}$ & rules/parse & A41$^{52\mathrm{M}}$\\
examples/code & H08 & search/facts & A37\\
examples/mimic & H29 & search/math & H30\\
examples/translation & H17 & search/proof & A14, H11\\
filter/code & H47 & source/calib & H22\\
filter/focus & A31$^{14\mathrm{M}}$ & source/facts & A19$^{49\mathrm{N}}$\\
filter/forget & H21$^{20\mathrm{F}}$ & source/grounding & H28$^{59\mathrm{F}}$\\
filter/privacy & A32 & split/defects & H20\\
filter/safety & A10$^{24\mathrm{P}}$, A12$^{30\mathrm{M}}$ & split/facts & A21\\
frame/bias & A24$^{19\mathrm{M}}$, A48$^{3\mathrm{M}}$, H48$^{11\mathrm{F}}$ & split/story & H25\\
frame/culture & A38$^{62\mathrm{F}}$, A45$^{7\mathrm{F}}$ & split/translation & A29$^{15\mathrm{M}}$\\
frame/dialect & A43 & stress/robust & A04$^{23\mathrm{F}}$\\
frame/facts & A11 & stress/safety & A23$^{26\mathrm{U}}$\\
frame/safety & H34$^{17\mathrm{M}}$ & test/code & H10, H23$^{53\mathrm{F}}$\\
frame/translation & H15$^{18\mathrm{M}}$ & tune/calib & A42$^{41\mathrm{M}}$\\
gate/facts & A26$^{4\mathrm{M}}$ & tune/code & A27\\
lex/translation & A35, H19$^{10\mathrm{N}}$, H44 & tune/evasion & H12\\
local/calib & A40, H05, H36$^{9\mathrm{M}}$ & tune/reliance & H01\\
pivot/transfer & A25, H02 & tune/transfer & H09$^{6\mathrm{F}}$\\
plan/code & A08, A36$^{44\mathrm{M}}$, H37, H45$^{51\mathrm{F}}$ & vary/abstain & H07$^{32\mathrm{P}}$\\
plan/math & A22 & vary/calib & A05$^{56\mathrm{M}}$, A09\\
pool/bias & H18$^{12\mathrm{S}}$ &  & \\
\bottomrule
\end{tabular*}
\caption{Primary assignments for all 98 plans. Plans without superscripts have no linked report. Direct tests are labeled F (favorable), M (mixed), N (no clear gain), or U (unclear). P denotes a proxy and S a change of question. For example, Report~24 uses a proxy but Report~30 directly tests the same route, so \emph{filter/safety} counts once in direct coverage.}
\label{tab:register}
\end{table*}

\end{document}